\documentclass[conference]{IEEEtran}
\usepackage{times}

\usepackage[numbers]{natbib}
\usepackage{multicol}
\usepackage[bookmarks=true]{hyperref}
\usepackage{amsmath}
\usepackage{amssymb}
\usepackage{graphicx}
\usepackage{xcolor}
\usepackage[normalem]{ulem}

\begin{document}

\title{
% How Can Source-Domain Demonstrations Improve RL Post-Training of VLAs Under Distribution Shift
% Model-based Real-World VLA RL with Source-Domain Demonstrations
% Your Demonstrations are Worth More than Actions for Real-World VLA RL
% Real-world RL Post-Training in Novel Environments without New Demonstrations
% What Can Demonstrations Offer Real-World VLA RL Beyond Imitation
%Beyond Imitating Demonstrations for Real-World RL Post-Training
Efficient Real-World RL Post-Training in OOD Environments
% Improving VLA RL Post-Training Under Distribution Shift with Source-Domain Demonstrations
% Generalizing Demonstrations to Enable Real-World RL for Contact-Rich Tasks
}

\author{\IEEEauthorblockN{Fan Yang\IEEEauthorrefmark{1}$^1$,
Ziqian Wang\IEEEauthorrefmark{1}$^1$,
Jialan Wu$^1$,
Dmitry Berenson$^{1,2}$}
\IEEEauthorblockA{\IEEEauthorrefmark{1}Equal contribution}
\IEEEauthorblockA{$^1$University of Michigan, Ann Arbor\\$^2$Samsung Research America}}

%\author{\authorblockN{Michael Shell}
%\authorblockA{School of Electrical and\\Computer Engineering\\
%Georgia Institute of Technology\\
%Atlanta, Georgia 30332--0250\\
%Email: mshell@ece.gatech.edu}
%\and
%\authorblockA{Twentieth Century Fox\\
%\and
%\authorblockN{James Kirk\\ and Montgomery Scott}
%\authorblockA{Starfleet Academy\\
%San Francisco, California 96678-2391\\

% avoiding spaces at the end of the author lines is not a problem with
% conference papers because we don't use \thanks or \IEEEmembership

%Homer Simpson\authorrefmark{2},
%Montgomery Scott\authorrefmark{3} and
%Eldon Tyrell\authorrefmark{4}}
%Telephone: (800) 555--1212, Fax: (888) 555--1212}
%\authorblockA{\authorrefmark{4}Tyrell Inc., 123 Replicant Street, Los Angeles, California 90210--4321}}

\maketitle

\begin{abstract}
Pretrained robot policies, such as Vision-Language-Action (VLA) models, can fail after supervised fine-tuning (SFT) when the task setup changes, especially on contact-rich tasks. Real-world reinforcement learning (RL) is widely used to adapt such policies, but when the SFT policy rarely succeeds in the target environment, existing real-world RL methods become inefficient and can fail to improve the policy. We study real-world RL in such out-of-distribution (OOD) target environments. Unlike most real-world RL methods, we collect no additional demonstrations in the OOD target environment, and instead reuse the demonstrations already collected for SFT. Our key insight is that the dynamics and the task progress captured by the demonstrations transfer to the OOD target environment even when the demonstrated actions do not. We propose DEPO, Dynamics-guided Exploration and Policy Optimization, which pretrains a dynamics model and a value function from the demonstrations, and uses both models to steer the exploration of the policy and to provide model-based gradients for optimizing flow-matching policies. On two contact-rich real-world tasks where the SFT policy has a near-zero success rate, DEPO reaches a success rate of 96.7\% within 75 minutes of wall-clock training time and 73.3\% within 54 minutes, while the strongest baseline reaches 56.7\% and 13.3\% with the same number of training episodes. Project page: \url{https://um-arm-lab.github.io/DEPO/}
\end{abstract}

\IEEEpeerreviewmaketitle

\section{Introduction}
\begin{figure}[t]
  \centering
  \includegraphics[width=0.45\textwidth]{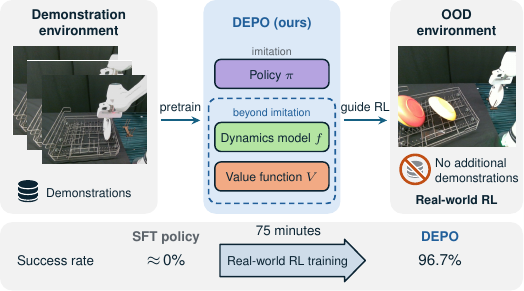}
  \caption{DEPO uses demonstrations beyond imitation for real-world RL post-training. In addition to the policy, DEPO pretrains a dynamics model and a value function from the demonstrations, and uses both models to guide RL in an out-of-distribution (OOD) environment, where no additional demonstrations are collected. On the real-world dishrack task, the success rate in the OOD environment rises from near zero to 96.7\% within 75 minutes.}
  \label{fig:pull_figure}
\end{figure}

Pretrained robot policies, such as Vision-Language-Action (VLA) models~\citep{brohan2023rt2, kim2024openvla, black2024pi0, intelligence2025pi_, intelligence2026pi07steerablegeneralistrobotic}, have shown strong performance on a variety of real-world manipulation tasks after supervised fine-tuning (SFT) on task demonstrations. However, even small changes in the pose or geometry of objects in the scene can cause SFT policy performance to degrade severely, especially for contact-rich tasks (see Sec. \ref{sec:results}). Recent methods use Reinforcement Learning (RL) in the real world to improve the performance of an SFT policy in such situations ~\citep{intelligence2025pi06vlalearnsexperience, xu2026rl, xiao2026self, wang2026q, wagenmaker2025steering}. Yet, real-world RL is often inefficient when the success rate of the SFT policy is low, generally requiring many hours of rollouts on the robot to find a high-performing policy~\citep{xu2026rl,luo2025precise,intelligence2025pi06vlalearnsexperience}. This inefficiency is prohibitively expensive when task environments change often. For example, consider the task of loading a dishrack (see Fig. \ref{fig:pull_figure}). The pose and arrangement of dishes in the dishrack can have many variations. Providing demonstrations that cover this large space is very time-consuming.

We seek to enable generalization across such task environment changes as efficiently as possible. Given a small number of demonstrations in a \textit{demonstration environment} (e.g. inserting a plate into an empty dishrack), our goal is to use those demonstrations to guide real-world RL to learn a high-success rate policy with a minimum of roll-outs in a new \textit{target environment} (e.g. where the pose and geometry of the dishrack have changed). We do not train the new policy from scratch, rather we adapt an existing policy, such as a VLA. This process is particularly challenging when the target environment is out-of-distribution (OOD) w.r.t the demonstrations (i.e. the observations and necessary actions are different enough to cause an SFT policy to degrade severely).

% Method overview: declared on page 1 so that it floats to the top of page 2.
\begin{figure*}[t]
  \centering
  \includegraphics[width=0.85\textwidth]{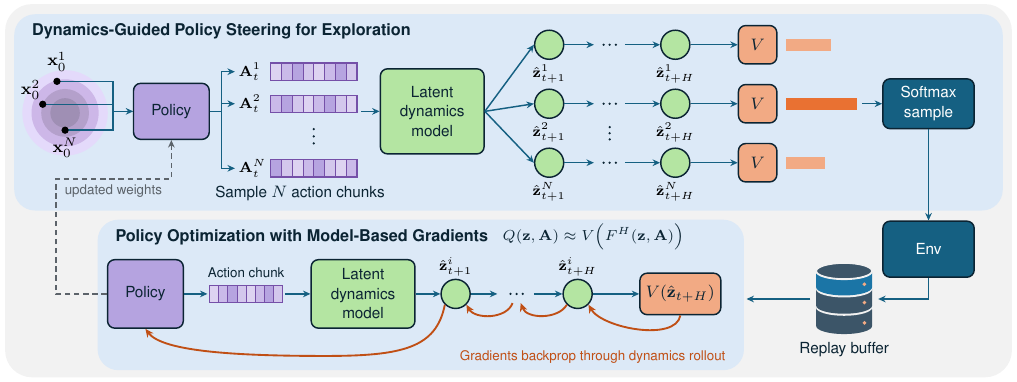}
  \caption{Top: for exploration, DEPO steers the policy toward high-value action chunks: the policy samples $N$ candidate action chunks, the dynamics model predicts the latent state reached by each candidate, the value function scores the predicted states, and the executed action chunk is sampled according to the scores. Bottom: for policy optimization, the value of an action chunk is estimated by rolling out the dynamics model and evaluating the value function, and the gradient with respect to the action chunk is used to update the policy.}
  \label{fig:method}
\end{figure*}

Performing RL post-training in OOD target environments is very inefficient because the SFT policy provides little guidance on how to interact with the new environment, and on how to quickly turn useful interactions into policy updates. To overcome this problem, existing methods collect demonstrations and/or human teleoperated interventions, in the target environment~\citep{ball2023efficient, xu2026rl, xiao2026self, intelligence2025pi06vlalearnsexperience}. However, applying these methods on tasks where environments change often creates a large labor burden, as human demonstrations/corrections must be obtained for every OOD target environment.

The key insight behind our approach to overcoming this challenge \textit{without human demonstrations/interventions in target environments} is that demonstrations contain more than the actions for a specific environment. Besides inputs and actions, demonstrations also implicitly contain information about the dynamics, i.e., how the environment responds to the actions of the robot, and about how a task progresses toward completion, which can be captured by a dynamics model and a value function, respectively.  In the OOD target environment, the robot may require different actions to accomplish the task, yet the knowledge about the dynamics and the task progress can remain useful. For example, when the dishwasher rack is rotated, the robot needs a different motion to insert the plate, but the plate still moves with the gripper in the same way, and a plate standing upright between two pins still indicates success.

Based on this insight, we propose DEPO: Dynamics-guided Exploration and Policy Optimization for RL post-training of pretrained flow-matching policies such as VLAs. DEPO pretrains a dynamics model and a value function from the SFT demonstrations, and keeps updating both models online during RL post-training in the OOD environment. For exploration, DEPO steers the policy toward high-value action chunks: DEPO samples multiple candidates from the policy, predicts the outcome of each candidate with the dynamics model, and favors the candidates with a high predicted value. 
%TODO: Need to mention in the method section why this model-based compoennt is discarded in the actual inference time policy
For policy optimization, DEPO estimates the value of an action chunk by rolling out the dynamics model and evaluating the value function at the predicted state, instead of learning a Q-function over action chunks, so that the consequences of actions are modeled explicitly. For policies that output an action in a single step, the gradient of such a model-based value estimate can be backpropagated through the model and into the policy~\citep{heess2015learning, hafner2019dream}. 
% Action chunking simplifies the model-based gradient: a conventional one-step policy is called at every stwellep of a model rollout, and the gradient passes through the policy each time, whereas a single output of an action-chunking policy covers the whole rollout, with no policy call inside the rollout. 
However, a flow-matching policy generates an action chunk through an iterative denoising process, where backpropagating through the full chain is costly and unstable. DEPO instead stops the model-based gradient at the action chunk and translates it into local velocity updates at individual denoising steps~\citep{wang2026q}. Both the dynamics and value function models are only used during training; the policy runs alone at deployment.

Our contributions are threefold: (1) we show that a dynamics model and a value function pretrained from demonstrations in the demonstration environment remain useful in an OOD target environment, and can guide real-world RL post-training there without additional demonstrations or interventions; (2) we propose DEPO for RL post-training of pretrained flow-matching policies such as VLAs, which uses the dynamics model and the value function to steer the exploration of the policy and to provide model-based gradients for policy optimization; and (3) on two contact-rich real-world manipulation tasks, dishrack loading and socket insertion, where the SFT policy has a near-zero success rate in the OOD target environments, DEPO reaches a success rate of 96.7\% within 75 minutes of training and 73.3\% within 54 minutes, respectively, while the strongest baseline reaches 56.7\% and 13.3\% with the same number of training episodes.
For context, prior real-world RL methods report hours of training per task even with demonstrations collected for the same task, e.g., 1 to 6 hours for HIL-SERL~\citep{luo2025precise} and up to 5 hours for RL Token~\citep{xu2026rl}, although these numbers are not directly comparable to ours due to the different tasks and setups.

\section{Related Work}
\textbf{Demonstrations in real-world RL.} Many real-world RL methods collect demonstrations, and often human interventions, in the environment where RL is performed~\citep{ball2023efficient, xu2026rl, xiao2026self, wang2026q, intelligence2025pi06vlalearnsexperience, luo2025precise, chen2025conrft, intelligence2026pi07steerablegeneralistrobotic}, so that RL only has to further improve a policy with a non-zero success rate. DEPO requires neither in the OOD target environment, and only reuses the demonstrations from the demonstration environment.

\textbf{World models for policy learning.} Prior model-based RL methods, which plan with the model~\citep{hansen2022temporal, lancaster2024modem} or backpropagate value gradients through the model~\citep{heess2015learning, hafner2019dream, liao2026supermimic}, consider policies that output a single action per step; DEPO instead applies the model-based gradient to a pretrained flow-matching VLA that outputs action chunks. Recent methods train flow-matching VLAs on rollouts imagined by a world model~\citep{guo2026vlaw, sharma2026world}, whereas DEPO only trains on real rollouts, and focuses on reusing demonstrations across environments.

\textbf{RL for flow-matching policies.} Rather than maximizing a critic by differentiating through the full denoising trajectory~\citep{wang2023diffusion}, value-gradient guidance methods convert action-space value gradients into local denoising supervision~\citep{psenka2024learning, liu2025value, li2026qlearning, wang2026q}. Compared to these methods, DEPO derives the action gradient from a learned dynamics model and value function instead of a Q-function over action chunks. Other methods keep the policy fixed and steer its sampling at deployment~\citep{wagenmaker2025steering, zhou2026test}; DEPO steers the policy only for exploration during RL.

\section{Problem Statement}
We assume access to a dataset of successful demonstrations $D = \{(\mathbf{o}_t, \mathbf{a}_t, \mathbf{o}_{t+1})\}_{t=1}^N$ collected in the demonstration environment, where $\mathbf{o}_t$ is the observation and $\mathbf{a}_t$ is the action. A pretrained flow-matching policy $\pi_\theta$, e.g., a VLA model, is fine-tuned on $D$ with SFT, and generates an action chunk~\citep{zhao2023learning} of $H$ steps, $\mathbf{A}_t = [\mathbf{a}_t, \mathbf{a}_{t+1}, \cdots, \mathbf{a}_{t+H-1}]$.

The policy is then trained with online RL in an OOD target environment, which shares the same task as the demonstration environment but differs in setup, such that the SFT policy has a low success rate. Demonstrations $D$ are collected only in the demonstration environment, and none in the OOD target environment. The demonstrations remain available during RL. We consider a sparse-reward setting with zero running rewards and a terminal payoff: an episode terminates at time step $T$ with $r(\mathbf{s}_T)=1$ for a success and $r(\mathbf{s}_T)=0$ otherwise, where $\mathbf{s}_t$ is the environment state.

The goal is to maximize the success rate of the policy in the OOD target environment within a limited budget of real-world RL episodes.
\section{Preliminaries: Off-Policy RL for Flow-Matching Policies}
A flow-matching policy $\pi_\theta$ generates an action chunk by integrating a velocity field $v_\theta(\mathbf{x}_u, u, \mathbf{o}_t)$ over $K$ discrete steps $0 = u_0 < u_1 < \cdots < u_K = 1$ from noise $\mathbf{x}_0 \sim \mathcal{N}(\mathbf{0}, \mathbf{I})$ to a clean action chunk $\mathbf{A}_t = \mathbf{x}_1$~\citep{lipman2022flow, black2024pi0, intelligence2025pi_}.

Off-policy flow-matching RL trains a critic $Q(\mathbf{o}_t, \mathbf{A}_t)$ from a replay buffer to update the policy along $\nabla_{\mathbf{A}} Q$. Because differentiating $Q$ through all $K$ denoising steps is costly and unstable~\citep{wang2023diffusion}, value-gradient guidance methods~\citep{psenka2024learning, liu2025value, li2026qlearning, wang2026q} convert clean-action value gradients into step-wise velocity supervision. While our approach is compatible with any method in this family, we build on Q-VGM~\citep{wang2026q}, which rolls out the current policy without gradients to obtain detached states $\mathbf{x}_{u_k}$ and matches the velocity field at the last $M$ denoising steps:
\begin{equation}
\mathcal{L}_\pi = \mathbb{E} \left[ \sum_{k=K-M}^{K-1} \left\| v_{\theta,k} - \operatorname{sg}\!\left[ v_{\mathrm{ref},k} + \Delta v_k \right] \right\|_2^2 \right],
\label{eq:value_gradient_matching}
\end{equation}
where $v_{\theta,k} = v_\theta(\mathbf{x}_{u_k}, u_k, \mathbf{o}_t)$ is the policy velocity and $v_{\mathrm{ref},k} = v_{\mathrm{ref}}(\mathbf{x}_{u_k}, u_k, \mathbf{o}_t)$ is that of an exponential-moving-average reference policy. At each late step $k$, Q-VGM predicts a clean chunk $\hat{\mathbf{A}}_k = \mathbf{x}_{u_k} + (1 - u_k)v_{\mathrm{ref},k}$ and shifts it along $\nabla_{\mathbf{A}} Q(\mathbf{o}_t, \hat{\mathbf{A}}_k)$ to form the local velocity correction $\Delta v_k$. 
% (see~\citep{wang2026q} for step-size and gating details). 
Crucially, these methods rely on accurate action-chunk gradients $\nabla_{\mathbf{A}} Q$, which are difficult to learn under sparse rewards~\citep{wang2026q}, especially from limited real-world interaction.
\section{Method}
% TODO: maybe incorporate: one can incorporate the demonstration to provide dense reward, however, the agent stil needs to turn such dense reward into value funciton and thus guide the right actions, whereas through value and dynamics, the guidance is more direct
Fig.~\ref{fig:method} gives an overview of DEPO. DEPO first pretrains a latent dynamics model $\mathbf{z}_{t+1} = f(\mathbf{z}_t, \mathbf{a}_t)$ and a value function $V(\mathbf{z}_t)$ from the demonstrations $D$, where $\mathbf{z}_t$ is the latent state encoded from the observation $\mathbf{o}_t$ (Sec.~\ref{sub_sec:pretraining}). During RL post-training in the OOD target environment, DEPO keeps updating the two models, and extends off-policy flow-matching RL with the two models in two ways: (1) for exploration, the two models predict the outcome of the action chunks sampled from the policy, and steer the policy toward the action chunks with a high predicted value (Sec.~\ref{sub_sec:exploration}); (2) for policy optimization, the value of an action chunk is factorized into dynamics prediction and state-value estimation, which provides the action gradient for the policy update (Sec.~\ref{sub_sec:policy_optimization}).

\subsection{Pretraining Dynamics and Value Function}
\label{sub_sec:pretraining}
We keep the dynamics model and the value function lightweight for computational efficiency, in contrast to large general-purpose world models and value functions~\cite{intelligence2025pi06vlalearnsexperience, intelligence2026pi07steerablegeneralistrobotic}, since the two models only need to be accurate for a single task. The two models share an encoder $E_\phi$, which maps the observation to the latent state, $\mathbf{z}_t = E_\phi(\mathbf{o}_t)$: a convolutional neural network (CNN) encodes the camera images, and the image features are concatenated with the robot proprioception and mapped to $\mathbf{z}_t$ by a multilayer perceptron. An exponential moving average $\bar{\phi}$ of the encoder parameters provides the training targets of the dynamics model: $\bar{\phi} \leftarrow (1-\tau)\bar{\phi} + \tau \phi$.
The dynamics model is trained with an $H$-step latent prediction loss:
\begin{equation}
\mathcal{L}_{\mathrm{dyn}} = \mathbb{E}_{D}
\left[ \sum_{k=1}^{H} \lambda^{k-1} \left\| \hat{\mathbf{z}}_{t+k} - \mathrm{sg}\!\left(E_{\bar{\phi}}(\mathbf{o}_{t+k})\right) \right\|^2 \right],
\end{equation}
where $\hat{\mathbf{z}}_{t+k} = f(\hat{\mathbf{z}}_{t+k-1}, \mathbf{a}_{t+k-1})$ with $\hat{\mathbf{z}}_t = \mathbf{z}_t$ is the latent state predicted by the dynamics model, and $\lambda$ down-weights predictions further into the future.
Predicting in the latent space avoids reconstructing images, but the loss can be trivially minimized if the encoder maps all observations to the same latent state. Two other objectives prevent such a collapse. The value loss, introduced below, is backpropagated to the shared encoder, so the latent state has to capture the progress toward task completion. An auxiliary inverse dynamics loss trains a model $g$ to recover the action from the latent states of a transition:
\begin{equation}
\mathcal{L}_{\mathrm{inv}} = \mathbb{E}_{D}
\left[ \left\| g\!\left(E_{\phi}(\mathbf{o}_t), E_{\phi}(\mathbf{o}_{t+1})\right) - \mathbf{a}_t \right\|^2 \right].
\end{equation}

The value function $V_\psi(\mathbf{z}_t)$ is trained with temporal-difference (TD) learning~\cite{sutton1988learning}. With zero running rewards and a terminal payoff, the loss is
\begin{equation}
  \begin{aligned}
  \mathcal{L}_V
  &= \mathbb{E}_{D}
  \left[
  \left(V_\psi(\mathbf{z}_t)
  -\operatorname{sg}[y_t]\right)^2
  \right], \\
  y_t
  &=
  \begin{cases}
  \gamma^{T-t}r(\mathbf{s}_T), & 0\le T-t\le n,\\
  \gamma^n V_{\bar{\psi}}(\mathbf{z}_{t+n}),
  & T-t>n.
  \end{cases}
  \end{aligned}
\end{equation}
% \begin{equation}
%   \mathcal{L}_V=\mathbb E_{ D}
%   \left[
%   \left(
%   V_\psi(z_t) - \operatorname{sg}\!\left[
%   \sum_{k=0}^{H-1}\gamma^k r_{t+k}
%   +\gamma^H V_{\bar{\psi}}(z_{t+H})
%   \right]
%   \right)^2
%   \right],
%   \label{e:value_function_loss}
% \end{equation}
where $\bar{\psi} \leftarrow (1-\tau)\bar{\psi} + \tau \psi$ is the exponential moving average of the value function parameters $\psi$, $n \in \{1, \ldots, H\}$ is the number of steps from $t$ to the end of the sampled $H$-step trajectory segment, and $\gamma$ is the discount factor. 

The encoder, the dynamics model, and the value function are trained jointly with the total loss $\mathcal{L} = \mathcal{L}_{\mathrm{dyn}} + \mathcal{L}_{\mathrm{inv}} + \mathcal{L}_V$. 

\subsection{Dynamics-Guided Policy Steering for Exploration}
\label{sub_sec:exploration}
Uninformative exploration is one of the major bottlenecks for the efficiency of real-world RL. Exploration typically relies on randomness in the actions of the policy, e.g., the initial noise of a flow-matching policy, and such randomness is blind to the outcome of the actions. In the OOD target environment, where the SFT policy rarely succeeds, many sampled action chunks can therefore provide little signal for learning. DEPO instead uses the dynamics model and the value function to steer the policy toward the action chunks with a high predicted value. The policy is steered through its initial noise~\citep{wagenmaker2025steering} to reuse its action prior. The two models remain informative there, since the OOD target environment shares the same task.

Specifically, DEPO samples $N$ candidate action chunks $\mathbf{A}_t^1, \ldots, \mathbf{A}_t^N$ from the policy with $N$ independent initial noises. The dynamics model is applied iteratively to predict the latent state after executing a candidate:
\begin{equation}
\begin{aligned}
F^1(\mathbf{z}_{t}, \mathbf{a}_{t})
  &= f(\mathbf{z}_{t}, \mathbf{a}_{t}), \\
F^{h+1}(\mathbf{z}_{t}, \mathbf{a}_{t:t+h})
  &= f\!\left(F^{h}(\mathbf{z}_{t}, \mathbf{a}_{t:t+h-1}),\, \mathbf{a}_{t+h}\right),
\end{aligned}
\end{equation}
for $h = 1, \ldots, H-1$, so that the $i$th candidate reaches $\hat{\mathbf{z}}_{t+H}^i = F^H(\mathbf{z}_{t}, \mathbf{A}_t^i)$. With zero running rewards, each candidate is scored by the discounted value of the predicted latent state, $\gamma^H V_{\psi}(\hat{\mathbf{z}}_{t+H}^i)$. The executed action chunk is then sampled from the candidates with the probability: $p_i \propto \exp\!\left(\tilde{V}_i / \beta\right)$,
where $\tilde{V}_i$ is the standardized score of the $i$th candidate, 
i.e., the score after subtracting the mean and dividing by the standard deviation of the scores of the $N$ candidates, 
and $\beta$ is the temperature. The steering is only applied when collecting rollouts during RL, and the policy is evaluated \textbf{without} steering, because the policy update shifts the output of the policy toward the high-value action chunks favored by the steering, and because running the policy alone keeps the deployment of a multi-task VLA free of task-specific models.

The two models are only used to rank the candidates, which limits the effect of model errors: an inaccurate score changes which candidate is executed, but the outcome is still observed in the real environment and used to update both models. In contrast, when a world model generates imagined rollouts for policy training~\cite{sharma2026world,guo2026vlaw}, the errors of the world model become part of the training data.

\subsection{Policy Optimization with Model-Based Gradients}
\label{sub_sec:policy_optimization}
The policy update in Eq.~\eqref{eq:value_gradient_matching} relies on the action gradient of a critic $Q(\mathbf{o}_t, \mathbf{A}_t)$. Learning such a critic can be difficult in our setting: the critic implicitly has to both predict the state reached after executing the action chunk and evaluate the value of that state. DEPO therefore factorizes the critic into dynamics prediction and state-value estimation: the dynamics model learns the effect of actions from the observed next state, a training signal available at every time step, and the value function only has to evaluate states. With zero running rewards,
\begin{equation}
Q(\mathbf{z}_t, \mathbf{A}_t) \approx \gamma^H V\!\left(F^H(\mathbf{z}_t, \mathbf{A}_t)\right).
\label{eq:q_factorization}
\end{equation}
This approximation assumes that the episode does not terminate before the end of the action chunk. If it terminates earlier, the terminal payoff is discounted by $\gamma^H$ instead of $\gamma^{T-t}$, which makes little difference for a small $H$. The gradient of the action $\mathbf{a}_{t+h}$ in the chunk, $h = 0, \ldots, H-1$, follows from the chain rule through the dynamics model,
\begin{equation}
\frac{\partial Q}{\partial \mathbf{a}_{t+h}} \approx \gamma^H
\frac{\partial V}{\partial \hat{\mathbf{z}}_{t+H}}
\frac{\partial \hat{\mathbf{z}}_{t+H}}{\partial \hat{\mathbf{z}}_{t+H-1}}
\cdots
\frac{\partial \hat{\mathbf{z}}_{t+h+2}}{\partial \hat{\mathbf{z}}_{t+h+1}}
\frac{\partial \hat{\mathbf{z}}_{t+h+1}}{\partial \mathbf{a}_{t+h}},
\label{eq:model_gradient}
\end{equation}
where $\hat{\mathbf{z}}_{t+k+1} = f(\hat{\mathbf{z}}_{t+k}, \mathbf{a}_{t+k})$ is the latent state predicted by the dynamics model with $\hat{\mathbf{z}}_t = \mathbf{z}_t$. In contrast, a critic over action chunks produces the gradient of all actions in one shot, without such temporal structure. By explicitly unrolling $f$ from the predicted chunk $\hat{\mathbf{A}}_k$ at each late denoising step, Eq.~\eqref{eq:model_gradient} propagates terminal value gradients backward through intermediate latent transitions, providing fine-grained credit assignment to each action $\mathbf{a}_{t+h}$ to drive the velocity correction $\Delta v_k$ in Eq.~\eqref{eq:value_gradient_matching}. Consequently, DEPO unifies exploration and policy optimization under the same dynamics and value models: $\gamma^H V(F^H(\mathbf{z}_t, \cdot))$ guides candidate selection during rollout collection while its trajectory gradient shapes the policy's velocity field during training.

% \subsection{Implementation Details}
% \label{sub_sec:implementation}
% The reference policy $v_{\mathrm{ref}}$ is an exponential moving average of the policy, and the improved action chunk $\mathbf{A}^{+}$ is kept only if its estimated value increases. During RL, the dynamics model and the value function are updated with both the demonstrations and the rollouts collected in the OOD environment.

\section{Experiments}
\label{sec:results}
Our experiments aim to answer the following questions: (Q1) Is DEPO more sample-efficient than existing RL post-training methods in the OOD target environment? (Q2) How much does each component of DEPO, i.e., the steering for exploration and the model-based gradient for policy optimization, contribute to the performance? (Q3) Does pretraining the dynamics model and the value function from the SFT demonstrations contribute to performance improvement? (Q4) Does DEPO enable efficient RL post-training on real-world contact-rich manipulation tasks?

% Setup and results figures: declared at the start of the experiments so that they float to the top of the next page, inside this section.
\begin{figure*}[t]
  \centering
  \setlength{\tabcolsep}{1.5pt}
  \newcommand{\envh}{0.15\textwidth}
  \begin{tabular}{@{}cccccc@{}}
    \multicolumn{6}{c}{\small Simulation} \\[1pt]
    \includegraphics[height=\envh]{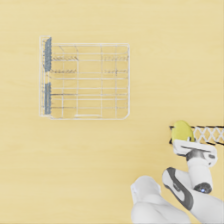} &
    \includegraphics[height=\envh]{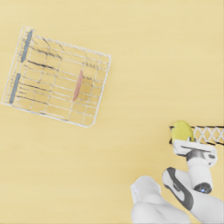} &
    \includegraphics[height=\envh]{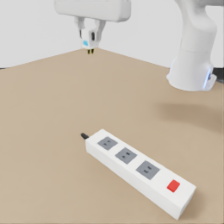} &
    \includegraphics[height=\envh]{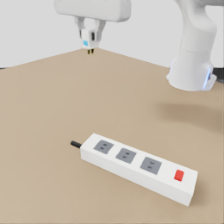} &
    \includegraphics[height=\envh]{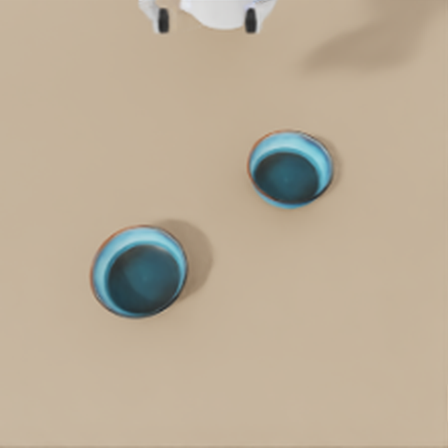} &
    \includegraphics[height=\envh]{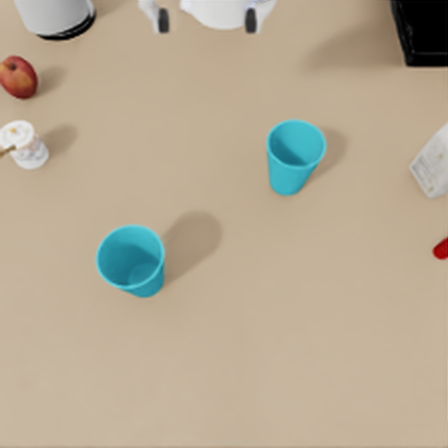} \\
    {\footnotesize (a) Dishrack, demo.} & {\footnotesize (b) Dishrack, OOD} & {\footnotesize (c) Socket, demo.} & {\footnotesize (d) Socket, OOD} & {\footnotesize (e) Stacking, demo.} & {\footnotesize (f) Stacking, OOD}
  \end{tabular}\\[4pt]
  \begin{tabular}{@{}cccc@{}}
    \multicolumn{4}{c}{\small Real world} \\[1pt]
    \includegraphics[height=\envh]{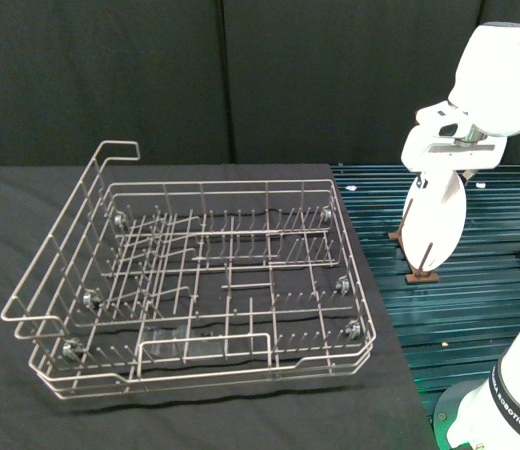} &
    \includegraphics[height=\envh]{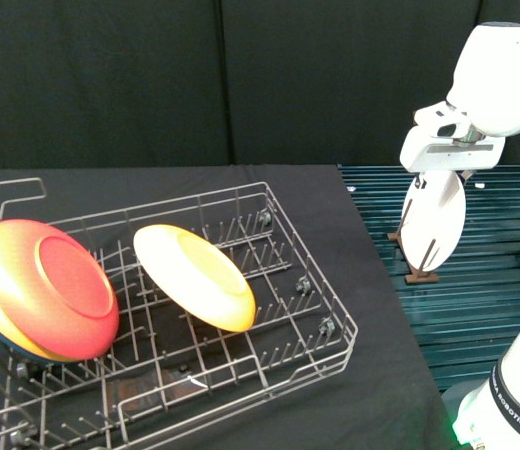} &
    \includegraphics[height=\envh]{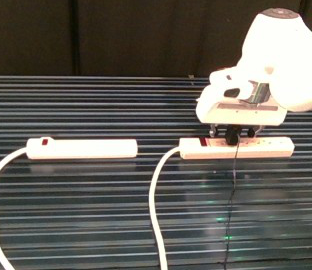} &
    \includegraphics[height=\envh]{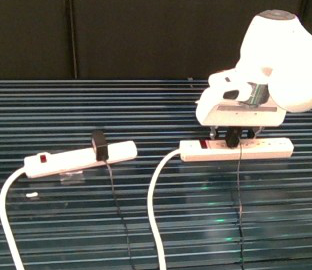} \\
    {\footnotesize (g) Dishrack, demo.} & {\footnotesize (h) Dishrack, OOD} & {\footnotesize (i) Socket, demo.} & {\footnotesize (j) Socket, OOD}
  \end{tabular}
  \caption{Demonstration and OOD target environments in simulation (top) and in the real world (bottom).}
  \label{fig:setup}
\end{figure*}
\begin{figure*}[t]
  \centering
  \includegraphics[width=0.9\textwidth]{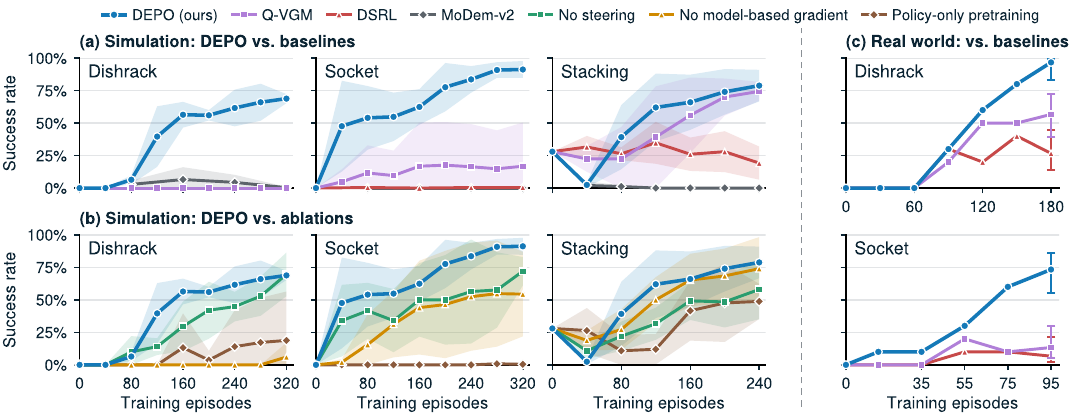}
  \caption{Success rate in the OOD target environment over training. (a) Comparison with the baselines and (b) ablations of DEPO in simulation: lines show the mean over 5 training seeds and shaded areas one standard deviation, and each checkpoint is evaluated for 50 episodes. (c) Real-world results: each intermediate checkpoint is evaluated for 10 episodes and the final checkpoint for 30 episodes, and error bars show the 95\% Wilson confidence interval of the final checkpoint.}
  \label{fig:results}
\end{figure*}
\subsection{Simulation Experiments}
\label{subsec:sim_experiment}
\subsubsection{Task and Environment Setup}
We consider three simulation tasks (Fig.~\ref{fig:setup}a--f): (1) Dishrack: the robot transports a plate from a drying rack to a dishrack, where the plate has to be inserted between two pins and stay upright. (2) Socket: the robot inserts a plug into a socket. (3) Stacking: the robot picks up a bowl and places it into another bowl. The first two tasks require precise control of contact beyond pick-and-place, e.g., the socket only tolerates millimeter-level misalignment, while the stacking task is less contact-rich. We collect 50 demonstrations per task in the demonstration environment, where the yaw angle of the dishrack or the socket is sampled from $\mathrm{U}[-5^{\circ}, 5^{\circ}]$, and the positions of the two bowls are sampled uniformly in a $30\,\mathrm{cm} \times 48\,\mathrm{cm}$ region, at least $20$\,cm apart. We fine-tune a single pretrained $\pi_{0.5}$ model~\citep{intelligence2025pi_} on the demonstrations of all three tasks. For each task, the dynamics model and the value function are pretrained on the demonstrations of that task only.

The OOD target environments of the dishrack and socket tasks change the pose of the objects, such that the SFT policy has a near-zero success rate. For the dishrack task, we add an obstacle plate in the middle of the dishrack, as when plates are loaded one after another, sample the yaw angle of the rack from $\mathrm{U}[-15^{\circ}, -5^{\circ}]$, and shift the rack by $15$\,cm along the negative $x$ direction. For the socket task, we sample the yaw angle of the socket from $\mathrm{U}[14^{\circ}, 16^{\circ}]$. These changes are small, but sufficient to reduce the success rate of the SFT policy to near zero, for two reasons: both tasks require precise control of contact, and 50 demonstrations can only cover a narrow distribution of setups for such contact-rich tasks.
For the stacking task, we target geometry changes: the bowls are replaced with taller cups, placed at two fixed positions with a variation of $\pm 2$\,cm, and kitchen objects are placed around the workspace as visual distractors. The SFT policy still has a success rate of 28\% in the OOD target environment of the stacking task.

Each method is trained for 320 episodes on the dishrack and socket tasks and for 240 episodes on the stacking task, with 5 random seeds. Every 40 episodes, the policy is evaluated for 50 episodes.
\subsubsection{Baseline and Ablation Methods}
We compare DEPO with three baselines: (1) DSRL~\citep{wagenmaker2025steering}, which keeps the pretrained policy fixed and trains a small network with RL to steer the policy through its initial noise; (2) Q-VGM~\citep{wang2026q}, an off-policy method that updates the policy with the action gradient of a learned Q-function, and corresponds to DEPO without the dynamics model and the value function; (3) MoDem-v2~\citep{lancaster2024modem}, a model-based real-world RL method, which trains a small single-step policy instead of a pretrained flow-matching policy. All methods are trained in the OOD target environment, where no additional demonstrations are collected. The Q-function of Q-VGM is also pretrained on the demonstrations collected in the demonstration environment. 

We also evaluate three variants of DEPO: (1) No steering: actions are sampled from the policy without the steering for exploration. (2) No model-based gradient: the policy is updated with the action gradient of a learned Q-function instead of the dynamics model and the value function. (3) Policy-only pretraining: the demonstrations are only used for SFT of the policy, and the dynamics model and the value function are trained from scratch during RL, which isolates the contribution of pretraining the two models from the demonstrations.

\subsubsection{Experiment Results}
\textbf{Comparison with baselines (Q1).} On the dishrack and socket tasks (Fig.~\ref{fig:results}a), where the SFT policy has a success rate of 0\% in the OOD target environment, DEPO reaches 69\% and 91\% within 320 training episodes, while no baseline exceeds 20\%. On the stacking task, where the SFT policy starts at 28\%, DEPO still learns faster in the early phase (62\% against 39\% for Q-VGM after 120 episodes), and Q-VGM reaches a comparable success rate after 240 episodes (74\% against 79\%). Q-VGM is therefore effective when the SFT policy already has a non-zero success rate, and struggles on the dishrack and socket tasks, where the SFT policy never succeeds. The contrast explains why existing real-world RL methods collect demonstrations in the OOD target environment before RL, which DEPO does not require.

\textbf{Contribution of each component (Q2).} The model-based gradient is the most important component on the dishrack and socket tasks (Fig.~\ref{fig:results}b), where replacing the gradient with the action gradient of a learned Q-function reduces the success rate from 69\% to 6\% and from 91\% to 54\%, respectively, whereas the two variants are comparable on the stacking task (74\% against 79\%). The steering speeds up learning on all three tasks, e.g., the variant without steering reaches 30\% against 56\% after 160 episodes on the dishrack task.

\textbf{Pretraining from demonstrations (Q3).} Pretraining the dynamics model and the value function from the demonstrations is essential: without the pretraining, the success rate drops to 19\%, 0\% and 49\% on the three tasks, which shows that the knowledge in the demonstrations transfers to the OOD target environments.

\subsection{Real-World Experiments}
\subsubsection{Experiment Setup}
We evaluate DEPO on the real-world counterparts of the two tasks with a Franka FR3 robot arm, a side camera, and a wrist camera (Fig.~\ref{fig:setup}g--j). The success of each episode is labeled by a human. As in simulation, 50 successful demonstrations are collected by teleoperation in the demonstration environment for each task, and used for SFT of the pretrained $\pi_{0.5}$ model. In the OOD target environments, we add obstacle plates to the dishrack and an obstacle plug to the socket, shift both objects, and rotate the dishrack by roughly $20^{\circ}$ and the socket by roughly $15^{\circ}$ in yaw. The poses are not intentionally randomized, but vary slightly across episodes because the scene is reset by a human. We compare DEPO with DSRL and Q-VGM, and train all methods in the same OOD target environment with no additional demonstrations. 

\subsubsection{Experiment Results}
\textbf{Real-world results (Q4).} Fig.~\ref{fig:results}c shows the success rates over training. The SFT policy has a near-zero success rate in the OOD target environments of both tasks. Within 180 training episodes on the dishrack and 95 on the socket task, DEPO reaches a success rate of 96.7\% (29/30) and 73.3\% (22/30), respectively, compared with 56.7\% and 13.3\% for Q-VGM, and 26.7\% and 6.7\% for DSRL. On the dishrack task, the evaluation success rates of all methods remain at zero for the first 60 training episodes; DEPO then keeps improving, while Q-VGM plateaus at around 50\% and DSRL fluctuates between 20\% and 40\%. On the socket task, which requires millimeter-level precision and is harder to explore, neither baseline exceeds 20\% throughout training, whereas DEPO reaches 73.3\%. The entire training of DEPO, including rollouts, resets and network updates, takes 75 minutes of wall-clock time on the dishrack task and 54 minutes on the socket task. 
These results show that DEPO enables efficient RL post-training on real-world contact-rich tasks in OOD target environments where no demonstrations are collected.

\section{Conclusion and Limitations}
We presented DEPO, which reuses the demonstrations collected in the demonstration environment to pretrain a dynamics model and a value function, and uses the two models to guide real-world RL post-training in OOD target environments without additional demonstrations. On two contact-rich real-world tasks, DEPO reaches success rates of 96.7\% and 73.3\% within 75 and 54 minutes of training, respectively.

DEPO does not handle arbitrary OOD target environments. First, the exploration relies on steering the SFT policy, so a target environment that requires substantially different actions remains challenging. Second, DEPO assumes that the pretrained dynamics model and value function remain informative in the OOD target environment, and the assumption can break under a larger shift.

\section*{Acknowledgments}
This work was partially supported by Samsung Research America. This article solely reflects the opinions and conclusions of its authors and should not be interpreted as necessarily representing the official policies, either expressed or implied, of the sponsors.
%% Use plainnat to work nicely with natbib. 
\bibliographystyle{plainnat}
\bibliography{references}

\end{document}